\documentclass[sigconf]{acmart}

\AtBeginDocument{%
  }

\usepackage{subcaption}
\usepackage{amsthm}
\usepackage{multirow}
\usepackage{colortbl}
\usepackage{enumitem}
\newtheorem{proposition}{Proposition}
\newtheorem*{proposition*}{Proposition}

\copyrightyear{2026}
\acmYear{2026}
\setcopyright{cc}
\setcctype{by}
\acmConference[MM '26]{Proceedings of the 34th ACM International Conference on Multimedia}{November 10--14, 2026}{Rio de Janeiro, Brazil}
\acmBooktitle{Proceedings of the 34th ACM International Conference on Multimedia (MM '26), November 10--14, 2026, Rio de Janeiro, Brazil}
\acmDOI{10.1145/3767308.3836104}
\acmISBN{979-8-4007-2213-4/2026/11}
\begin{document}

\title{ADROIT: Adaptive Decision for Reasoning-Optimized Interleaved Thought in Multimodal Reasoning}

\author{Xiping Li}
\orcid{0009-0004-3403-7714}
\affiliation{%
  \institution{Nanyang Technological University}
  \city{Singapore}
  \country{Singapore}}
\affiliation{%
  \institution{Harbin Institute of Technology (Shenzhen)}
  \city{Shenzhen}
  \country{China}}
\email{lihsiping@gmail.com}

\author{Jianghong Ma}
\authornote{Corresponding author.}
\orcid{0000-0002-0524-3584}
\affiliation{%
  \institution{Shenzhen Key Laboratory of Internet Information Collaboration}
  \city{Shenzhen}
  \country{China}}
\affiliation{%
  \institution{Harbin Institute of Technology (Shenzhen)}
  \city{Shenzhen}
  \country{China}}
\affiliation{%
  \institution{City University of Hong Kong, Shenzhen Research Institute}
  \city{Shenzhen}
  \country{China}}
\email{majianghong@hit.edu.cn}
\email{jianghma2-c@my.cityu.edu.hk}

\renewcommand{\shortauthors}{Xiping Li \& Jianghong Ma}

\begin{abstract}
Interleaved-modal Chain-of-Thought (I-MCoT) has enhanced the capabilities of Vision-Language Models (VLMs) in Visual Question Answering (VQA) by grounding the reasoning process in inserted visual evidence. However, existing approaches often operate under a largely unexamined assumption that visual insertions are advantageous. In contrast, our analysis reveals a fundamental trade-off: while the introduced visual information aids reasoning, the insertion action could impair reasoning fluency and model performance, with the impairment scaling with token quantity and insertion frequency. Ultimately, the detrimental effects can outweigh the benefits of visual insertion. In this paper, we propose ADROIT, a training-free I-MCoT framework that explicitly models and resolves this trade-off via two synergistic components: (1) Visual Sufficiency Trigger (VST), which helps a VLM avoid superfluous insertions by identifying insertion moments where the gain from visual information is theoretically guaranteed. 
(2) Optimal Transport Planner (OTP), which retrieves the compact, most reasoning-relevant, and semantically coherent visual evidence for a VLM by formulating evidence selection as an entropy-regularized optimal transport problem. Extensive experiments on five benchmarks and four backbones confirm the consistent superiority of our proposed approach. Our code is available at \url{https://github.com/HsipingLi/ADROIT}.
\end{abstract}



\maketitle

\begin{figure*}[t]
  \centering

   \includegraphics[width=\linewidth]{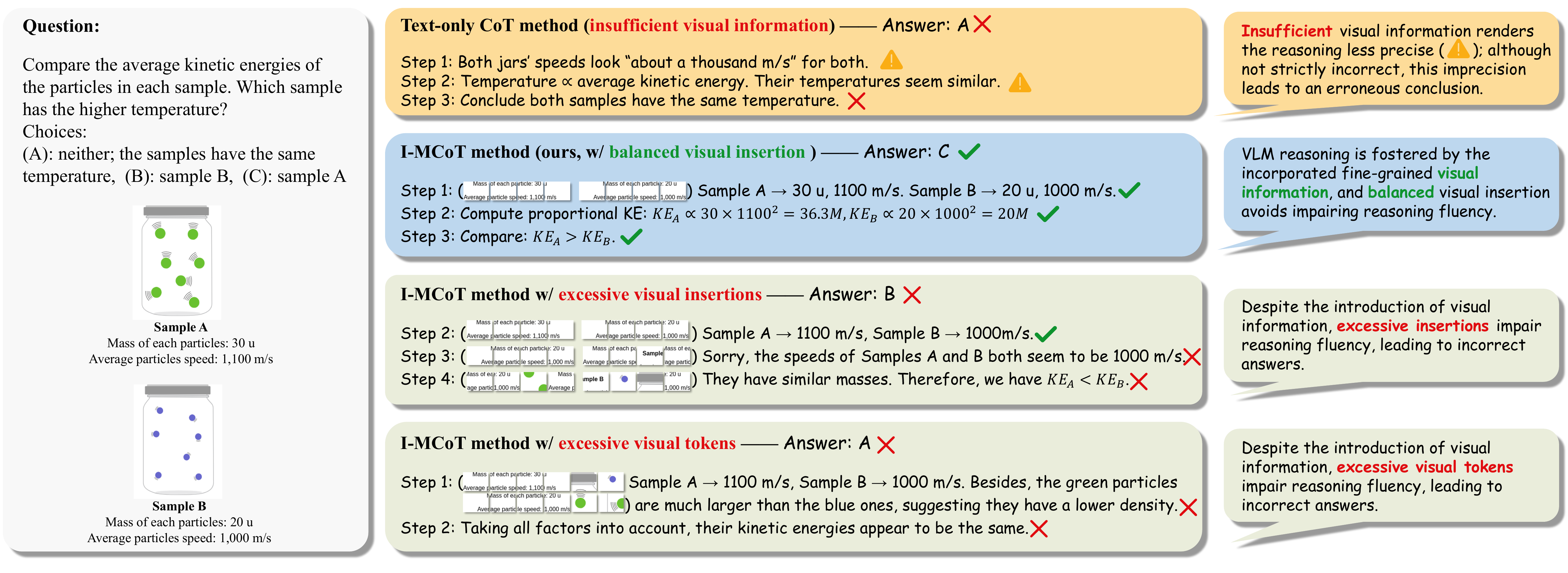}
   
   \caption{A qualitative example of the information-fluency trade-off in visual reasoning. For a given VQA task, Text-only CoT fails due to insufficient fine-grained visual information. Conversely, methods with excessive insertions or evidence fail due to highly impaired reasoning. In contrast, our approach identifies critical moments and integrates salient visual patches to yield the correct answer. We defer more qualitative visualizations comparing the visual evidence retrieved by our approach and that of ICoT to \textbf{Figure~\ref{fig:qualitative visualizations in terms of evidence}}.
}

   \label{fig: intuitive examples}
\end{figure*}

\section{Introduction}
\label{sec:intro}

Chain-of-Thought (CoT)~\cite{cot1,cot_2,cot3,cot2} has substantially advanced the reasoning capabilities of Large Language Models (LLMs)~\cite{cot1, cot2, cot3, cot4, cot5, cot7,cot8, cot_5, cot_6, cot_7, cot_8, cot_9}, and its extension to Vision-Language Models (VLMs) has become a central approach for multimodal reasoning. Early multimodal CoT methods generate text-only rationales~\cite{ccdot, ddcot, scaffold, mmcot}, which fail to convey fine-grained visual information~\cite{icot}.

To address this limitation, recent I-MCoT approaches~\cite{icot, aimcot} ground the reasoning process in visual evidence extracted from the input image and inserted into the reasoning chain. However, existing methods typically presume that every insertion is beneficial without assessing the potential detrimental effects. 

To bridge the gap, we explicitly analyze this in Section~\ref{sec:motivation}, identifying a critical trade-off between reasoning fluency and visual information. On the one hand, the inserted evidence indeed improves model performance. On the other hand, the insertion action itself might disrupt reasoning fluency, which is closely associated with reasoning quality~\cite{perplexity_1, perplexity_quality_2, perplexity_quality_3}. Specifically, the fluency (quantified by Perplexity) reflects how coherent and semantically consistent the generated rationales remain~\cite{perplexity_1, roscoe}. Reduced fluency manifests as abrupt semantic shifts, omitted intermediate inferences, and grammatical inconsistencies, all of which degrade the quality of generated rationales~\cite{perplexity_1, roscoe}. 
In Section~\ref{sec:motivation}, we further identify that this adverse effect scales with both the quantity of visual evidence and the insertion frequency. 
While moderate insertions yield a performance peak, excessive visual tokens ($N_V=512$) and frequent insertions ($p_V=1.0$) severely disrupt reasoning fluency, ultimately degrading model performance by approximately 40\% and 8\% relative to that peak. 
We provide qualitative examples in Figures~\ref{fig: intuitive examples} and~\ref{fig:qualitative visualizations in terms of evidence}.

To explicitly model and resolve this information-fluency trade-off, we propose \textbf{ADROIT}---\textbf{A}daptive \textbf{D}ecision framework for \allowbreak\textbf{R}easoning-\textbf{O}ptimized \textbf{I}nterleaved \textbf{T}hought. Unlike prior heuristic-driven methods, ADROIT is a principled, training-free I-MCoT framework that inserts the compact, most reasoning-relevant yet coherent evidence \emph{only} at moments theoretically identified as truly beneficial. ADROIT transcends existing paradigms via two synergistic components: (1) \textbf{Visual Sufficiency Trigger (VST)}, which determines \emph{when} visual insertion is justified. Instead of relying on naive attention scores, VST quantifies the expected informational benefit of any pending insertion. This provides a \textbf{theoretical guarantee} that an insertion is triggered only when its informational benefit strictly outweighs the expected fluency impairment. (2) \textbf{Optimal Transport Planner (OTP)}, which determines \emph{what} to insert. Rather than employing sub-optimal attention ranking or computationally prohibitive greedy probing, OTP casts evidence selection as an entropy-regularized optimal transport problem. This formulation achieves a {global optimization} by systematically modeling the interplay of three critical factors: the model's current visual demand, the {supply} of available visual information, and the internal semantic {coherence} among the patches. The closed-form solution to this problem efficiently yields reliable evidence that is compact, maximally relevant, and internally coherent.

Our contributions are as follows:
\begin{itemize}[topsep=0.5mm, partopsep=0pt, itemsep=0pt, leftmargin=18pt]
    \item To the best of our knowledge, we offer the first study to identify and resolve the information-fluency trade-off in visual reasoning.
    \item Departing from prior heuristic approaches, we propose {ADROIT}, a principled, training-free framework that explicitly resolves this trade-off with solid theoretical guarantees and a global optimization formulation.
    \item Comprehensive experiments confirm that our proposed approach remains robust (requiring no dataset-specific tuning) and computationally deployable even when the critical hyperparameters vary across a broad range.

    \item Extensive experiments on five VQA benchmarks, four VLM backbones, and diverse shot settings confirm that ADROIT consistently outperforms the state-of-the-art baselines (e.g., relative improvements of +9.8\% and +10.3\% on MathVista and MMMU, respectively, with LLaVA-OneVision1.5-8B).
\end{itemize}

\section{Related Work}
\label{sec:related work}

In this section, we review recent advances in visual reasoning.

\textbf{Text-only Approaches.} Early approaches in visual reasoning focused on augmenting VLMs with text-only rationales. Methods like MMCoT~\cite{mmcot} and DDCoT~\cite{ddcot} generate textual rationales to structure the problem before the final answer. Other works improve grounding by incorporating structured text, such as scene graphs (CCoT)~\cite{ccdot} or spatial coordinate grids (SCAFFOLD)~\cite{scaffold}. Despite enhancing reasoning, the textual rationales these methods rely on struggle to convey fine-grained visual information \cite{icot}.

\textbf{Interleaved-modal Approaches.} To address the limitations of text-only rationales, I-MCoT approaches~\cite{aimcot,icot} have emerged to introduce visual information via image patches into the reasoning chain. 
ICoT~\cite{icot} inserts patches with the highest VLM attention scores into the CoT at a fixed interval. AIM-CoT~\cite{aimcot} greedily maximizes information gain via multiple forward passes when the text-to-vision attention shift is significant.

In contrast to these heuristic-driven baselines, ADROIT explicitly identifies and resolves the information--fluency trade-off through a principled, theoretically grounded approach. It advances prior work in two ways: (1) \textbf{Theoretical guarantee over heuristics:} instead of interval- or attention-based triggers, VST quantitatively bounds the expected visual information gain and triggers an insertion only when its benefit outweighs the fluency impairment. (2) \textbf{Global optimization over heuristic selection:} rather than simple attention ranking or costly greedy search, OTP formulates evidence selection as an entropy-regularized optimal transport problem. This yields a compact routing plan that jointly aligns dynamic visual demand and semantic coherence, delivering robust reasoning performance with high computational efficiency. A related decision arises in referring audio-visual segmentation, where Hu et al.~\cite{hu2026think} assess the need for extra reasoning before generation, whereas ADROIT decides when to insert visual evidence during generation.

\begin{figure}[t]
        \begin{subfigure}{0.495\linewidth} 
         \includegraphics[width=\linewidth]{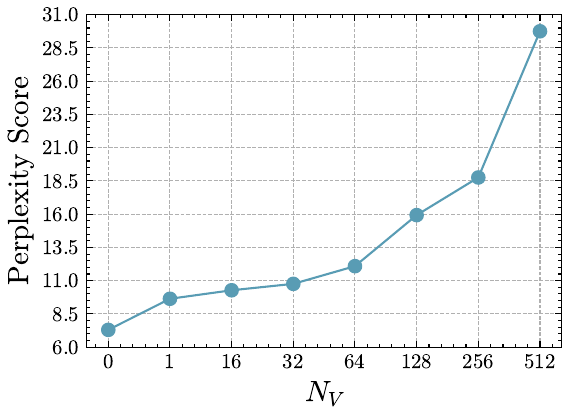}
       \caption{PPL w/ varied $N_V$.}
    \end{subfigure}
    \hfill 
    \begin{subfigure}{0.495\linewidth}
       \includegraphics[width=\linewidth]{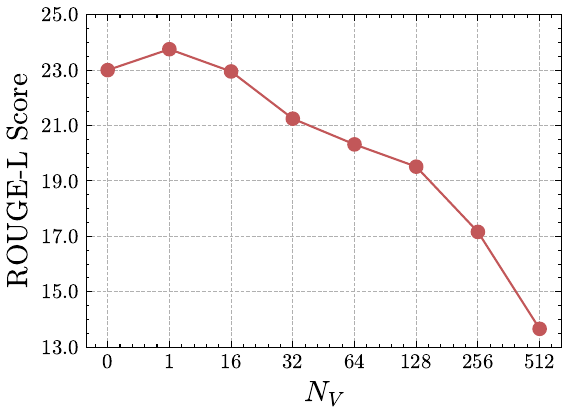}
       \caption{ROUGE-L w/ varied $N_V$.}
    \end{subfigure}

        \begin{subfigure}{0.495\linewidth} 
         \includegraphics[width=\linewidth]{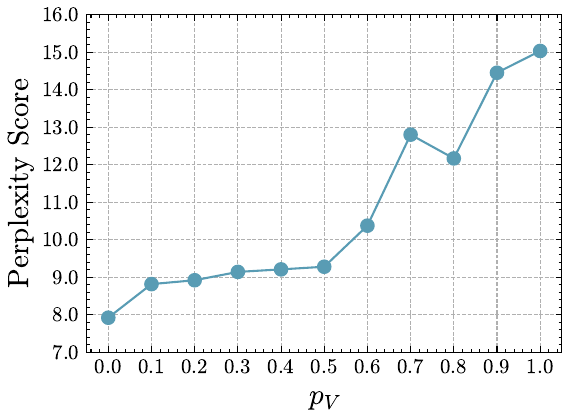}
       \caption{PPL w/ varied $p_V$.}
    \end{subfigure}
    \hfill
    \begin{subfigure}{0.495\linewidth}
       \includegraphics[width=\linewidth]{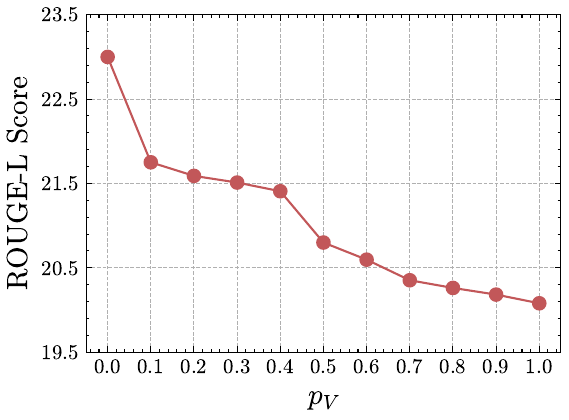}
       \caption{ROUGE-L w/ varied $p_V$.}
    \end{subfigure}

    \caption{Reasoning fluency and model performance under different patch numbers ($N_V$) and frequencies ($p_V$). All inserted patches are patch[0].}

    \label{fig:motivation1}
  \end{figure}

\section{Motivation}
\label{sec:motivation}

In this section, we aim to confirm the information-fluency trade-off overlooked by emerging I-MCoT frameworks by exploring the two \textbf{Research Questions (RQs)} as follows:

%

\noindent \textbf{RQ1}: Does the insertion action itself degrade autoregressive fluency regardless of its content?

\noindent \textbf{RQ2}: When visual tokens carry information, how does model performance vary with visual token budget and insertion frequency?

\subsection{Experimental Design}
Following existing research~\cite{perplexity_1,perplexity_2,perplexity_3,perplexity_4,perplexity_5,aimcot,icot}, we adopt Perplexity (PPL) to measure fluency and ROUGE-L for model performance on LLaVA-W benchmark~\cite{llava-w}. The key control is patch[0], a patch with minimal semantic content, to isolate insertion cost. We vary the number of visual tokens $N_V$ and insertion probability $p_V$ after each output period (``.''), and compare: no insertion; insertion of patch[0]; and insertion of informative patches selected by a representative I-MCoT selector~\cite{icot}.

\subsection{Finding 1: Insertion Impairs Fluency}
\label{sec:motivation_part_1}
The insertion action itself impairs reasoning fluency regardless of content. To isolate this effect, we insert the token of patch[0], a patch with minimal semantic content, to measure the cost of the insertion action alone. As shown in Figure~\ref{fig:motivation1}, this action increases Perplexity (PPL), indicating worse fluency, and decreases ROUGE-L relative to the no-insertion baseline. This impairment is not a fixed cost; it scales significantly with both the number of inserted tokens ($N_V$) and the insertion frequency ($p_V$).

\begin{figure}[t]
        \begin{subfigure}{0.49\linewidth} 
         \includegraphics[width=\linewidth]{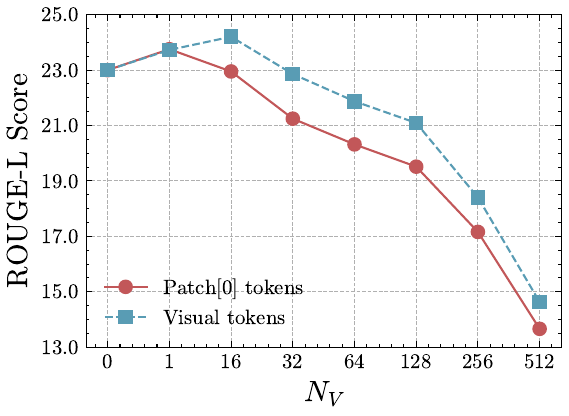}
    
      \caption{A comparison of model performance w/ and w/o visual information (blue and red respectively).}
    \end{subfigure}
    \hfill
    \hspace{0.1mm}
    \begin{subfigure}{0.49\linewidth}
       \includegraphics[width=\linewidth]{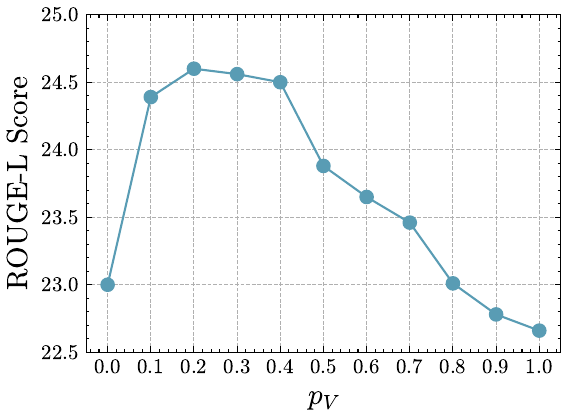}
    
      \caption{Model performance under different insertion frequencies $p_V$ w/ visual information.}
    \end{subfigure}

    \caption{Model performance under different numbers of visual tokens ($N_V$) and insertion frequencies ($p_V$).}

    \label{fig:motivation_2}
  \end{figure}

\subsection{Finding 2: Limited Returns of Visual Content}
\label{sec:motivation_part_2}
While informative visual patches initially improve performance versus no insertion, these gains are non-monotonic. As seen in Figure~\ref{fig:motivation_2}, we observe a clear trade-off: beyond a modest $N_V$ or at excessive $p_V$, the marginal gains diminish and become negative. This trend demonstrates that the fluency impairment identified in Finding 1 eventually outweighs the informational benefit of visual content.

\begin{figure}[t]
  \centering

   \includegraphics[width=0.9\linewidth]{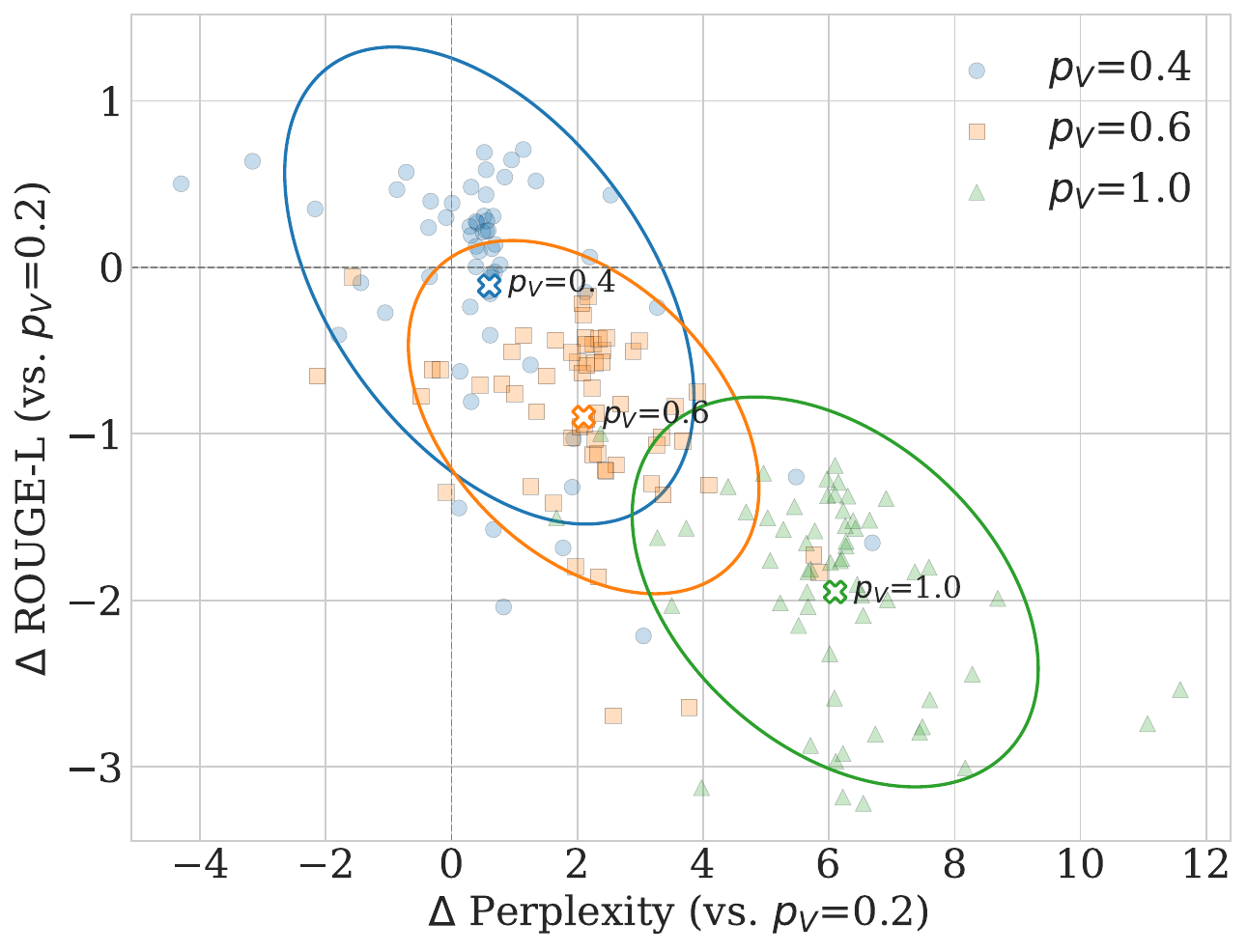}

\caption{Per-sample scatter plot comparing fluency loss ($\Delta$PPL) with performance drop ($\Delta$ROUGE-L) for variants with insertion probability $p_V\in\{0.4,0.6,1.0\}$ relative to the baseline $p_V=0.2$. Points follow a clear top-left to bottom-right trajectory as $p_V$ increases, indicating a strong negative correlation between $\Delta$PPL and $\Delta$ROUGE-L. Ellipses indicate 95\% confidence intervals. Patches are selected by ICoT~\cite{icot}.}

   \label{fig:experiment: sample experiments}
\end{figure}

To better understand the underlying trade-off, Figure~\ref{fig:experiment: sample experiments} provides a granular, per-sample analysis. By comparing the 3 variants ($p_V=0.4, 0.6$ and $1.0$) against the stronger baseline ($p_V=0.2$), we plot the change in fluency ($\Delta$PPL) versus performance ($\Delta$ROUGE-L). The distributions for increasing $p_V$ follow a distinct top-left to bottom-right trajectory, which confirms the strong negative correlation between fluency loss and performance drop and provides strong evidence that the fluency disruption identified in Finding 1 is a key mechanism driving the performance degradation.

\subsection{Implications}
These findings elucidate the suboptimality of existing I-MCoT heuristics: they neither mitigate insertion-induced fluency degradation nor guarantee sufficient informational utility. An effective I-MCoT framework necessitates (a) a principled gating mechanism that permits insertion strictly when the information gain is assured, and (b) a selector that extracts compact yet reliable visual evidence to offset the intrinsic cost of insertion. These desiderata directly motivate the VST and OTP modules proposed in this work, as detailed in Section~\ref{sec:methodology}.

\begin{figure*}[t]
  \centering

   \includegraphics[width=0.93\linewidth]{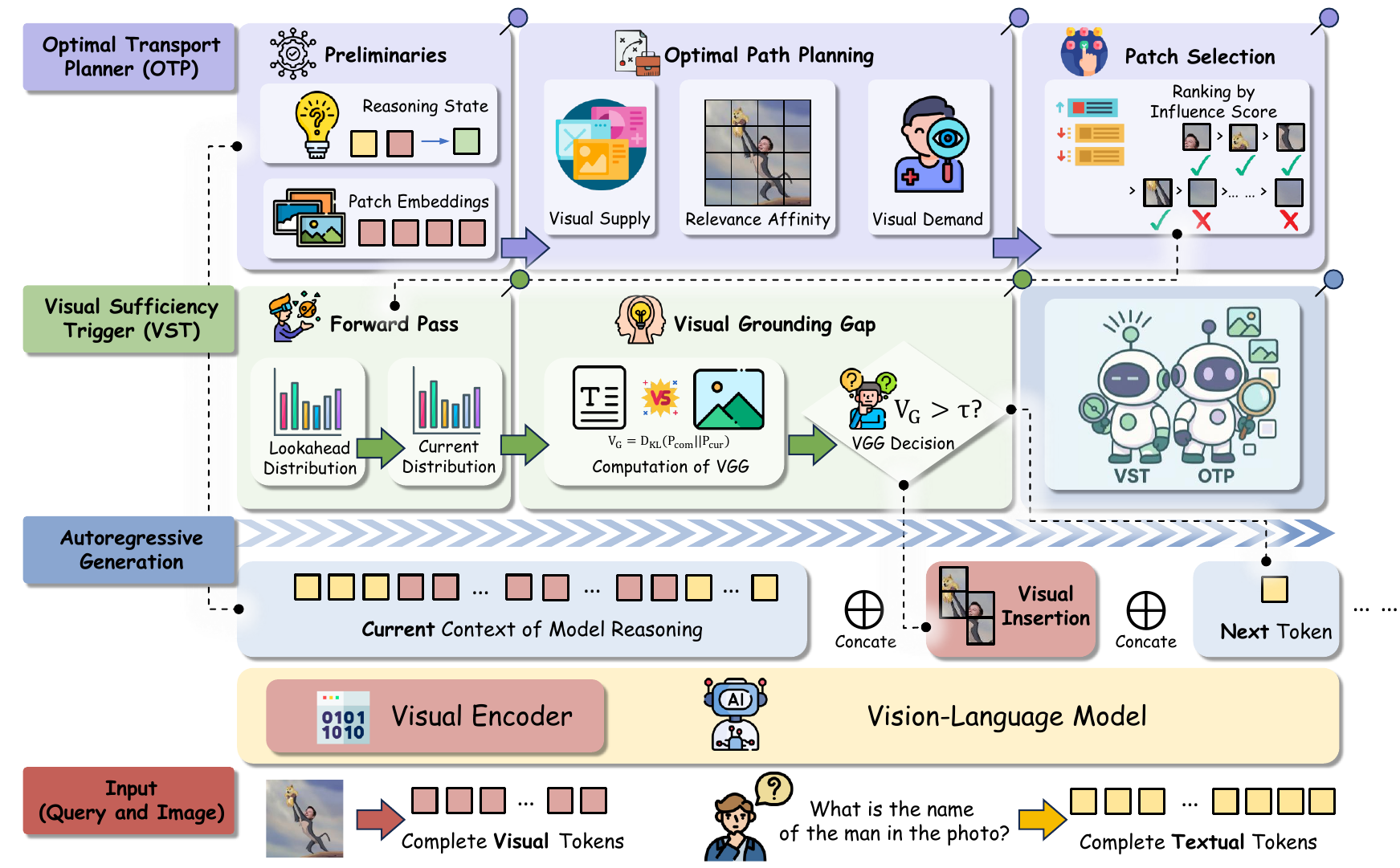}
   \caption{
Framework overview. During the autoregressive generation, ADROIT dynamically determines when and what visual information to incorporate. OTP selects a compact, most reasoning-relevant, and semantically coherent set of patches, while VST evaluates their expected information gain via VGG. Evidence is inserted only when $V_G$ surpasses the threshold $\tau$, ensuring its benefit outweighs the expected fluency impairment. 
}

   \label{fig: framework overview}
\end{figure*}

\section{Methodology}
\label{sec:methodology}

We aim to develop a principled, training-free I-MCoT framework that adaptively incorporates reliable visual evidence while rigorously preserving reasoning fluency. To achieve this, we introduce {ADROIT}, a synergistic framework consisting of two modules (illustrated in Figure~\ref{fig: framework overview}): 
1) {VST}, which determines \textit{when} visual insertion is theoretically justified; and
2) {OTP}, which determines \textit{what} visual patches (i.e., evidence) to insert.

Unlike existing heuristic approaches, ADROIT explicitly models the interaction between patch selection and insertion triggering. During autoregressive generation, our framework operates via a tightly coupled, two-stage inference pipeline:
\begin{itemize}[topsep=0.5mm, partopsep=0pt, itemsep=0pt, leftmargin=18pt]
    \item \textbf{Stage 1: Provisional Patch Selection (OTP).} At each potential insertion point (e.g., any sentence ending), OTP evaluates the current reasoning state and extracts a compact and semantically coherent set of reasoning-relevant candidate patches.
    \item \textbf{Stage 2: Information-Driven Gating (VST).} VST computes the expected information gain of the pending evidence. These selected patches are committed to the VLM's context \textit{only if} the informational benefit strictly outweighs the fluency impairment threshold.
\end{itemize}

We present our methodology top-down: Section \ref{sec:methodology_vst} details VST as the core component defining insertion objectives, while Section \ref{sec:methodology_otp} introduces OTP as the optimization engine that extracts the satisfying patches.

\subsection{Visual Sufficiency Trigger (VST)}
\label{sec:methodology_vst}

Existing approaches often struggle to identify critical insertion moments, leading to fluency degradation. To address this, we introduce VST, a dynamic gating module that quantitatively evaluates the expected utility of a pending insertion and triggers it only when the visual information of evidence surpasses a beneficial threshold.

\textbf{Visual Grounding Gap (VGG) Computation.} To make the intractable Conditional Mutual Information (CMI) computable, we design VGG as a tractable surrogate that serves as its pointwise variational lower bound. Given the current reasoning context $Z_c$ and a candidate visual patch set $Z_v$ (efficiently proposed by OTP), VGG computes the KL-divergence between the model's next-token distributions with and without visual information:
\begin{equation}
V_G = D_{KL}(P_{com}||P_{cur}).
\end{equation}
Specifically, $P_{cur} = p(Y_1|z_c)$ is directly obtained from the standard autoregressive generation. To obtain $P_{com} = p(Y_1|z_c, z_v)$, VST performs a lightweight \textit{lookahead} forward pass by tentatively concatenating $z_v$ to $z_c$. As quantified in our complexity analysis, this design introduces only marginal overhead.

\textbf{Trigger Mechanism.} Based on the computed VGG, VST makes a hard routing decision using a predefined threshold $\tau$:
\begin{equation}
\mathbb{I}_{\text{insert}}=
\begin{cases}
1, V_G>\tau,\\
0, V_G\leq \tau,
\end{cases}
\end{equation}
The pending evidence is committed to the context only when $\mathbb{I}_{\text{insert}} = 1$, supporting subsequent reasoning with fine-grained visual information.

\textbf{Theoretical Guarantee.} Unlike existing heuristic triggers, VST ensures the expected visual information of an insertion through the following guarantees:

\begin{proposition}
\textbf{Pointwise Guarantee}: For any context information $z_c$ and potential visual information $z_v$, the instance-level CMI $i(z_v; Y \mid z_c)$ is lower-bounded by VGG $V_G(z_c, z_v)$:
$$i(z_v; Y \mid z_c) \geq V_G(z_c, z_v).$$
\end{proposition}

\begin{proposition}
\textbf{Expected Guarantee}: The conditional expected information gain over triggered insertions satisfies:
\begin{align}
&\mathbb{E}[i(z_v; Y \mid z_c) \mid \mathbb{I}_{\text{insert}} = 1] 
\\\ge &\mathbb{E}[V_G(z_c, z_v) \mid V_G \geq \tau] \geq \tau.
 \nonumber
\end{align}
\end{proposition}

These propositions guarantee a minimum expected information gain of $\tau$, averting fluency degradation from superfluous evidence.

\subsection{Optimal Transport Planner (OTP)}
\label{sec:methodology_otp}

In light of the fact that additional visual tokens further degrade reasoning fluency, a complementary yet critical task is to select a compact, reasoning-relevant, yet semantically coherent set of visual patches as evidence. We formulate this patch selection as an Entropy-Regularized Optimal Transport problem~\cite{kantorovich_ot}. By solving this problem, OTP derives an optimal routing plan that simultaneously models the following three core properties:

(1) \textbf{Visual Supply Formulation.} We represent the prior availability of information from all $M$ image patches as a supply distribution $v = (v_1,\dots,v_M)$.
In the absence of reliable priors, we use a uniform prior (i.e., $v_i = 1/M$) to avoid bias from heuristic alternatives such as object-centricity or atypicality.

(2) \textbf{Reasoning Demand Computation.} We quantify the model's current need for visual information via a demand distribution $\mu$. It is computed via softmax over the alignment scores between the model's current reasoning state $Z_{\mathrm{cur}}[-1]$ and the embeddings $e_V$ of each visual patch $V_j$:
\begin{equation}
\mu_j = \frac{\exp(s_j)}{\sum_{k=1}^M \exp(s_k)}, \quad s_j = Z_{\mathrm{cur}}[-1] \cdot e_V[j].
\end{equation}
We use the final hidden state $Z_{\mathrm{cur}}[-1]$ as the reasoning state representation.

(3) \textbf{Semantic Affinity Construction.} To ensure semantic coherence among selected patches, we compute a pairwise cost matrix using cosine distance: $C_{ij} = 1 - \mathrm{Cosine}(e_V[i], e_V[j])$.  This distance penalty is then mapped to a positive affinity matrix $A_{ij} = \exp(-C_{ij}/\varepsilon)$, where $\varepsilon>0$ controls the temperature. The final relevance-affinity score is derived as $S_{ij} = \mu_j A_{ij}$, modeling both reasoning relevance and semantic coherence. 

We use cosine cost to emphasize semantic direction.

\textbf{Entropy-Regularized Routing.} To achieve our goal of routing supply according to demand-weighted affinities, OTP then proposes a transport plan $P\in\mathbb{R}_{\ge 0}^{M\times M}$ that maximizes the total relevance-affinity reward:
\begin{align}
&P^* = \text{argmax}_{P\ge 0} \sum_{i,j} P_{ij} S_{ij} + \lambda H(P) \label{eq:objective_new} \\
&\text{s.t.} \quad \sum_{j=1}^{M} P_{ij} = v_i, \quad \forall i=1,\cdots,M, \label{eq:row_constraint}
\end{align}
where $H(P) = - \sum_{i,j} P_{ij} \log P_{ij}$ is the Shannon entropy and $\lambda>0$ is the regularization weight, both introduced to penalize degenerate allocations. This formulation yields a highly efficient, row-wise closed-form solution:
\begin{equation}
P_{ij}^* = v_i \cdot \frac{\exp\!\big(S_{ij}/\lambda\big)}{\sum_{k=1}^M \exp\!\big(S_{ik}/\lambda\big)}.
\label{eq:plan_closed_form}
\end{equation}

\textbf{Transport Influence Score (TIS).} Building upon the solution $P^*$, we define the final score of a visual patch $V_i$ as its total contribution to the optimized objective in Equation~\ref{eq:objective_new} as follows:
\begin{equation}
\mathrm{TIS}(V_i) = \sum_j P_{ij}^* S_{ij} = \sum_j P_{ij}^*\,\mu_j \exp(-C_{ij}/\varepsilon).
\label{eq:tis_new}
\end{equation}
As the objective maximized in Equation~\ref{eq:objective_new}, TIS measures how effectively a visual patch satisfies the model's visual demand while preserving the overall semantic coherence. Finally, OTP selects the $K$ patches with the highest TIS scores, yielding compact, coherent, yet highly relevant evidence.

\section{Experiments}
\label{sec:experiments}

\begin{table*}[t!]
    \centering
    \caption{Main results on four VLM backbones. LLaVA-W uses ROUGE-L; all other benchmarks use Accuracy. Header numbers denote the number of shots. \textbf{Bold} and \underline{underline} mark the best and second-best results; \textcolor[HTML]{009B00}{\textit{Improv.}} is ADROIT's relative gain over the second-best method.}
    \label{tab: main results}

    \footnotesize
    \setlength{\tabcolsep}{0.5pt} 
    \renewcommand{\arraystretch}{1.0}

    \newcommand{\methodgroup}[1]{%
      \addlinespace[1pt]
      \multicolumn{14}{l}{\cellcolor{gray!6}\textit{#1}}\\ 
      \addlinespace[2pt]
    }

    \begin{minipage}[t]{0.495\textwidth}
        \centering
        \resizebox{\linewidth}{!}{
        \begin{tabular}{@{}l | cc | cc | cccc | cccc | c@{}}
            \toprule
             \textbf{Benchmark} & \multicolumn{2}{c}{\scriptsize LLaVA-W} & \multicolumn{2}{c}{\scriptsize M3CoT} & \multicolumn{4}{c}{\scriptsize ScienceQA} & \multicolumn{4}{c}{\scriptsize MathVista} & \multicolumn{1}{c}{\scriptsize MMMU} \\
            \cmidrule(lr){2-3} \cmidrule(lr){4-5} \cmidrule(lr){6-9} \cmidrule(lr){10-13} \cmidrule(lr){14-14}
             \textbf{Shot} &  0 &  1 &  0 &  1 &  0 &  2 &  4 &  8 &  0 &  2 &  4 &  8 &  0 \\
            \midrule

            \multicolumn{14}{c}{\cellcolor{gray!10}\textbf{Chameleon-\allowbreak7B}} \\
            \midrule

            \methodgroup{(1) Text-Only CoT methods}
             No-CoT   & 13.1 & 23.9 & 29.1 & 28.4 & 47.7 & 48.2 & 48.5 & 48.1 & 34.2 & 34.6 & 34.9 & 34.5 & 26.5 \\
             MMCoT    & 20.4 & 20.6 & 28.5 & 30.6 & 49.0 & 50.1 & 50.8 & 50.3 & 34.8 & 35.1 & 35.4 & 35.0 & 26.8 \\
             DDCoT    & 20.2 & 23.1 & 28.6 & 29.8 & 49.8 & 48.9 & 49.3 & 49.0 & 35.1 & 35.4 & 35.6 & 35.2 & 27.2 \\
             CCoT     & 22.1 & 24.5 & 29.4 & 31.4 & 50.2 & 51.0 & 51.5 & 51.1 & 35.5 & 35.9 & 36.2 & 35.8 & 27.5 \\
             SCAFFOLD & 21.7 & 24.7 & 29.6 & 31.1 & 48.5 & 47.2 & 47.6 & 47.1 & 34.9 & 35.2 & 35.5 & 35.1 & 27.0 \\

            \methodgroup{(2) I-MCoT methods}
             ICoT     & 25.2 & 27.6 & 29.8 & 32.3 & 51.0 & 52.8 & 53.5 & 52.9 & 36.8 & 37.2 & 37.8 & 37.1 & 28.4 \\
             AIM-CoT   & \underline{29.8} & \underline{32.0} & \underline{31.4} & \underline{32.8} & \underline{53.1} & \underline{54.2} & \underline{54.8} & \underline{54.3} & \underline{37.5} & \underline{38.5} & \underline{39.1} & \underline{38.6} & \underline{29.2} \\

            \midrule
            \methodgroup{\textbf{(3) Our Method}}
            
             \textbf{ADROIT} & \textbf{31.9} & \textbf{33.8} & \textbf{32.4} & \textbf{34.0} & \textbf{56.3} & \textbf{57.2} & \textbf{57.9} & \textbf{57.5} & \textbf{40.1} & \textbf{41.0} & \textbf{41.8} & \textbf{41.3} & \textbf{31.8} \\
            
             \textcolor[HTML]{009B00}{\textit{Improv.}} & 
             \textcolor[HTML]{009B00}{\scriptsize +7.1\%} & \textcolor[HTML]{009B00}{\scriptsize +5.6\%} & 
             \textcolor[HTML]{009B00}{\scriptsize +3.2\%} & \textcolor[HTML]{009B00}{\scriptsize +3.7\%} & 
             \textcolor[HTML]{009B00}{\scriptsize +6.0\%} & \textcolor[HTML]{009B00}{\scriptsize +5.5\%} & \textcolor[HTML]{009B00}{\scriptsize +5.7\%} & \textcolor[HTML]{009B00}{\scriptsize +5.9\%} & 
             \textcolor[HTML]{009B00}{\scriptsize +6.9\%} & \textcolor[HTML]{009B00}{\scriptsize +6.5\%} & \textcolor[HTML]{009B00}{\scriptsize +6.9\%} & \textcolor[HTML]{009B00}{\scriptsize +7.0\%} & 
             \textcolor[HTML]{009B00}{\scriptsize +8.9\%} \\

            \midrule
            \multicolumn{14}{c}{\cellcolor{gray!10}\textbf{Qwen2-VL-7B}} \\
            \midrule

            \methodgroup{(1) Text-Only CoT methods}
             No-CoT   & 32.7 & 33.5 & 43.6 & 45.4 & 56.3 & 63.8 & 64.5 & 64.0 & 49.5 & 50.1 & 50.5 & 50.0 & 39.2 \\
             MMCoT    & 30.7 & 31.4 & 40.1 & 42.5 & 51.3 & 57.5 & 58.5 & 57.9 & 48.8 & 49.5 & 49.9 & 49.2 & 38.5 \\
             DDCoT    & 31.2 & 32.8 & 42.6 & 45.7 & 55.2 & 64.1 & 65.0 & 64.6 & 49.8 & 50.2 & 50.8 & 50.3 & 39.6 \\
             CCoT     & 29.4 & 33.9 & 43.3 & 44.1 & 56.4 & 63.2 & 64.0 & 63.5 & 50.1 & 50.8 & 51.2 & 50.7 & 39.9 \\
             SCAFFOLD & 31.8 & 33.1 & 41.7 & 44.9 & 53.7 & 62.0 & 62.8 & 62.2 & 49.2 & 49.8 & 50.4 & 49.9 & 39.0 \\

            \methodgroup{(2) I-MCoT methods}
             ICoT     & 34.2 & 35.7 & 44.1 & 46.0 & 56.8 & 64.8 & 65.6 & 65.1 & 52.5 & 53.5 & 54.1 & 53.6 & 41.5 \\
             AIM-CoT   & \underline{36.3} & \underline{37.3} & \underline{44.7} & \underline{46.6} & \underline{57.4} & \underline{65.8} & \underline{66.5} & \underline{66.1} & \underline{53.4} & \underline{54.5} & \underline{55.2} & \underline{54.7} & \underline{42.2} \\

            \midrule
            \methodgroup{\textbf{(3) Our Method}}
            
             \textbf{ADROIT} & \textbf{38.0} & \textbf{39.2} & \textbf{46.2} & \textbf{48.1} & \textbf{59.0} & \textbf{67.2} & \textbf{68.0} & \textbf{67.5} & \textbf{56.8} & \textbf{58.2} & \textbf{58.9} & \textbf{58.4} & \textbf{45.6} \\
            
             \textcolor[HTML]{009B00}{\textit{Improv.}} & 
             \textcolor[HTML]{009B00}{\scriptsize +4.7\%} & \textcolor[HTML]{009B00}{\scriptsize +5.1\%} & 
             \textcolor[HTML]{009B00}{\scriptsize +3.4\%} & \textcolor[HTML]{009B00}{\scriptsize +3.2\%} & 
             \textcolor[HTML]{009B00}{\scriptsize +2.8\%} & \textcolor[HTML]{009B00}{\scriptsize +2.1\%} & \textcolor[HTML]{009B00}{\scriptsize +2.3\%} & \textcolor[HTML]{009B00}{\scriptsize +2.1\%} & 
             \textcolor[HTML]{009B00}{\scriptsize +6.4\%} & \textcolor[HTML]{009B00}{\scriptsize +6.8\%} & \textcolor[HTML]{009B00}{\scriptsize +6.7\%} & \textcolor[HTML]{009B00}{\scriptsize +6.8\%} & 
             \textcolor[HTML]{009B00}{\scriptsize +8.1\%} \\
            \bottomrule
        \end{tabular}
        }
    \end{minipage}
    \hfill
    \begin{minipage}[t]{0.495\textwidth}
        \centering
        \resizebox{\linewidth}{!}{
        \begin{tabular}{@{}l | cc | cc | cccc | cccc | c@{}}
            \toprule
            \tiny \textbf{Benchmark} & \multicolumn{2}{c}{\scriptsize LLaVA-W} & \multicolumn{2}{c}{\scriptsize M3CoT} & \multicolumn{4}{c}{\scriptsize ScienceQA} & \multicolumn{4}{c}{\scriptsize MathVista} & \multicolumn{1}{c}{\scriptsize MMMU} \\
            \cmidrule(lr){2-3} \cmidrule(lr){4-5} \cmidrule(lr){6-9} \cmidrule(lr){10-13} \cmidrule(lr){14-14}
            \tiny \textbf{Shot} & \tiny 0 & \tiny 1 & \tiny 0 & \tiny 1 & \tiny 0 & \tiny 2 & \tiny 4 & \tiny 8 & \tiny 0 & \tiny 2 & \tiny 4 & \tiny 8 & \tiny 0 \\
            \midrule

            \multicolumn{14}{c}{\cellcolor{gray!10}\textbf{LLaVA-OneVision1.5-\allowbreak8B}} \\
            \midrule

            \methodgroup{(1) Text-Only CoT methods}
             No-CoT   & 39.5 & 41.2 & 50.4 & 51.5 & 67.1 & 68.0 & 68.3 & 67.9 & 69.6 & 70.5 & 70.8 & 70.4 & 55.4 \\
             MMCoT    & 39.2 & 40.8 & 49.9 & 51.1 & 66.8 & 67.6 & 68.1 & 67.8 & 68.9 & 69.8 & 70.5 & 70.2 & 54.8 \\
             DDCoT    & 40.1 & 41.5 & 50.8 & 51.9 & 67.5 & 68.4 & 68.6 & 68.5 & 69.2 & 70.2 & 70.9 & 70.5 & 55.1 \\
             CCoT     & 39.8 & 41.3 & 51.2 & 52.1 & 68.2 & 69.1 & 69.6 & 69.3 & 70.1 & 71.2 & 71.8 & 71.4 & 56.0 \\
             SCAFFOLD & 40.5 & 41.8 & 51.0 & 52.0 & 67.9 & 68.8 & 69.4 & 69.0 & 69.8 & 70.9 & 71.5 & 71.1 & 55.8 \\

            \methodgroup{(2) I-MCoT methods}
             ICoT     & 42.1 & 43.5 & 52.3 & 53.8 & 69.5 & 71.2 & 71.5 & 70.8 & 71.3 & 73.4 & 73.9 & 72.5 & 57.1 \\
             AIM-CoT   & \underline{43.6} & \underline{44.9} & \underline{53.1} & \underline{54.4} & \underline{70.8} & \underline{72.5} & \underline{73.1} & \underline{72.8} & \underline{72.5} & \underline{74.8} & \underline{75.6} & \underline{75.2} & \underline{58.3} \\

            \midrule
            \methodgroup{\textbf{(3) Our Method}}
            
             \textbf{ADROIT} & \textbf{45.8} & \textbf{47.2} & \textbf{56.9} & \textbf{58.4} & \textbf{74.9} & \textbf{76.8} & \textbf{77.5} & \textbf{77.6} & \textbf{79.6} & \textbf{82.0} & \textbf{83.0} & \textbf{82.8} & \textbf{64.3} \\
            
             \textcolor[HTML]{009B00}{\textit{Improv.}} & 
             \textcolor[HTML]{009B00}{\scriptsize +5.0\%} & \textcolor[HTML]{009B00}{\scriptsize +5.1\%} & 
             \textcolor[HTML]{009B00}{\scriptsize +7.2\%} & \textcolor[HTML]{009B00}{\scriptsize +7.4\%} & 
             \textcolor[HTML]{009B00}{\scriptsize +5.8\%} & \textcolor[HTML]{009B00}{\scriptsize +5.9\%} & \textcolor[HTML]{009B00}{\scriptsize +6.0\%} & \textcolor[HTML]{009B00}{\scriptsize +6.6\%} & 
             \textcolor[HTML]{009B00}{\scriptsize +9.8\%} & \textcolor[HTML]{009B00}{\scriptsize +9.6\%} & \textcolor[HTML]{009B00}{\scriptsize +9.8\%} & \textcolor[HTML]{009B00}{\scriptsize +10.1\%} & 
             \textcolor[HTML]{009B00}{\scriptsize +10.3\%} \\

            \midrule
            \multicolumn{14}{c}{\cellcolor{gray!10}\textbf{Qwen3-VL-\allowbreak32B}} \\
            \midrule

            \methodgroup{(1) Text-Only CoT methods}
             No-CoT   & 46.5 & 48.2 & 63.7 & 64.5 & 85.2 & 85.5 & 85.6 & 85.4 & 83.8 & 84.2 & 84.4 & 84.3 & 76.0 \\
             MMCoT    & 45.8 & 47.6 & 63.2 & 64.1 & 84.8 & 85.1 & 85.3 & 85.1 & 83.2 & 83.9 & 84.1 & 83.8 & 75.5 \\
             DDCoT    & 46.9 & 48.5 & 63.9 & 64.8 & 85.0 & 85.3 & 85.5 & 85.3 & 83.5 & 84.0 & 84.2 & 84.1 & 75.8 \\
             CCoT     & 47.2 & 48.8 & 64.1 & 65.0 & 85.6 & 85.9 & 86.1 & 85.9 & 84.1 & 84.7 & 85.0 & 84.8 & 76.4 \\
             SCAFFOLD & 46.0 & 47.8 & 64.0 & 64.9 & 85.4 & 85.7 & 85.9 & 85.6 & 83.9 & 84.5 & 84.8 & 84.5 & 76.2 \\

            \methodgroup{(2) I-MCoT methods}
             ICoT     & 49.5 & 51.0 & 64.8 & 65.7 & 86.1 & 86.5 & 86.7 & 86.4 & 84.9 & 85.6 & 85.9 & 85.3 & 77.1 \\
             AIM-CoT   & \underline{51.2} & \underline{52.5} & \underline{65.5} & \underline{66.4} & \underline{86.8} & \underline{87.3} & \underline{87.6} & \underline{87.5} & \underline{85.6} & \underline{86.5} & \underline{87.1} & \underline{87.0} & \underline{78.0} \\

            \midrule
            \methodgroup{\textbf{(3) Our Method}}
            
             \textbf{ADROIT} & \textbf{53.5} & \textbf{55.1} & \textbf{67.7} & \textbf{69.5} & \textbf{89.2} & \textbf{89.9} & \textbf{90.2} & \textbf{90.2} & \textbf{89.8} & \textbf{90.9} & \textbf{91.5} & \textbf{91.5} & \textbf{82.7} \\
            
             \textcolor[HTML]{009B00}{\textit{Improv.}} & 
             \textcolor[HTML]{009B00}{\scriptsize +4.5\%} & \textcolor[HTML]{009B00}{\scriptsize +5.0\%} & 
             \textcolor[HTML]{009B00}{\scriptsize +3.4\%} & \textcolor[HTML]{009B00}{\scriptsize +4.7\%} & 
             \textcolor[HTML]{009B00}{\scriptsize +2.8\%} & \textcolor[HTML]{009B00}{\scriptsize +3.0\%} & \textcolor[HTML]{009B00}{\scriptsize +3.0\%} & \textcolor[HTML]{009B00}{\scriptsize +3.1\%} & 
             \textcolor[HTML]{009B00}{\scriptsize +4.9\%} & \textcolor[HTML]{009B00}{\scriptsize +5.1\%} & \textcolor[HTML]{009B00}{\scriptsize +5.1\%} & \textcolor[HTML]{009B00}{\scriptsize +5.2\%} & 
             \textcolor[HTML]{009B00}{\scriptsize +6.0\%} \\
            \bottomrule
        \end{tabular}
        }
    \end{minipage}
    
\end{table*}

\subsection{Experimental Setup} 
\label{sec:experimental setup}

\textbf{Benchmarks.} We conduct experiments on five representative VQA benchmarks: M3CoT~\cite{m3cot}, ScienceQA~\cite{sqa}, LLaVA-Bench In-the-Wild (LLaVA-W)~\cite{llava-w}, MathVista~\cite{mv:mathvista}, and MMMU~\cite{mmmu}. 

\noindent \textbf{Baselines.} Baselines across diverse paradigms are introduced:
\begin{enumerate}[label=(\arabic*), topsep=0.5mm, partopsep=0pt, itemsep=0pt, leftmargin=18pt]
    \item Text-only CoT: DDCoT~\cite{ddcot}, MMCoT~\cite{mmcot}, CCoT~\cite{ccdot}, and SCAFFOLD~\cite{scaffold}.

    \item Interleaved-modal CoT: ICoT~\cite{icot} and AIM-CoT~\cite{aimcot}.
\end{enumerate}

\noindent \textbf{Backbones.} Four mainstream VLM backbones are introduced for implementation: Chameleon-\allowbreak7B~\cite{chameleon}, Qwen2-VL-7B~\cite{qwen}, LLaVA-OneVision1.5-\allowbreak8B~\cite{llava-ov}, and Qwen3-VL-\allowbreak32B~\cite{qwen3}.





\subsection{Performance Comparison}
\label{sec:performance comparison}

As shown in Table~\ref{tab: main results}, our proposed framework consistently establishes new state-of-the-art performance across varied configurations. Beyond the overall improvements, the results reveal three critical insights regarding ADROIT's superiority:

\textbf{1) Generalization Across Model Capacities.} 
The performance gap between ADROIT and heuristic I-MCoT methods (ICoT and AIM-CoT) remains substantial not only on earlier models like \allowbreak Chameleon-7B but also on state-of-the-art architectures like Qwen3-VL-32B (e.g., yielding up to +6.0\% relative improvement on MMMU). This consistently demonstrates that the information-fluency trade-off is an inherent challenge in multimodal reasoning, rather than a byproduct of weak model capabilities. Even highly advanced models suffer from fluency degradation when overwhelmed with superfluous visual tokens. ADROIT's model-agnostic VST effectively resolves this tension regardless of the backbone's capacity.

\begin{figure}[h!]
  \centering

   \includegraphics[width=\columnwidth]{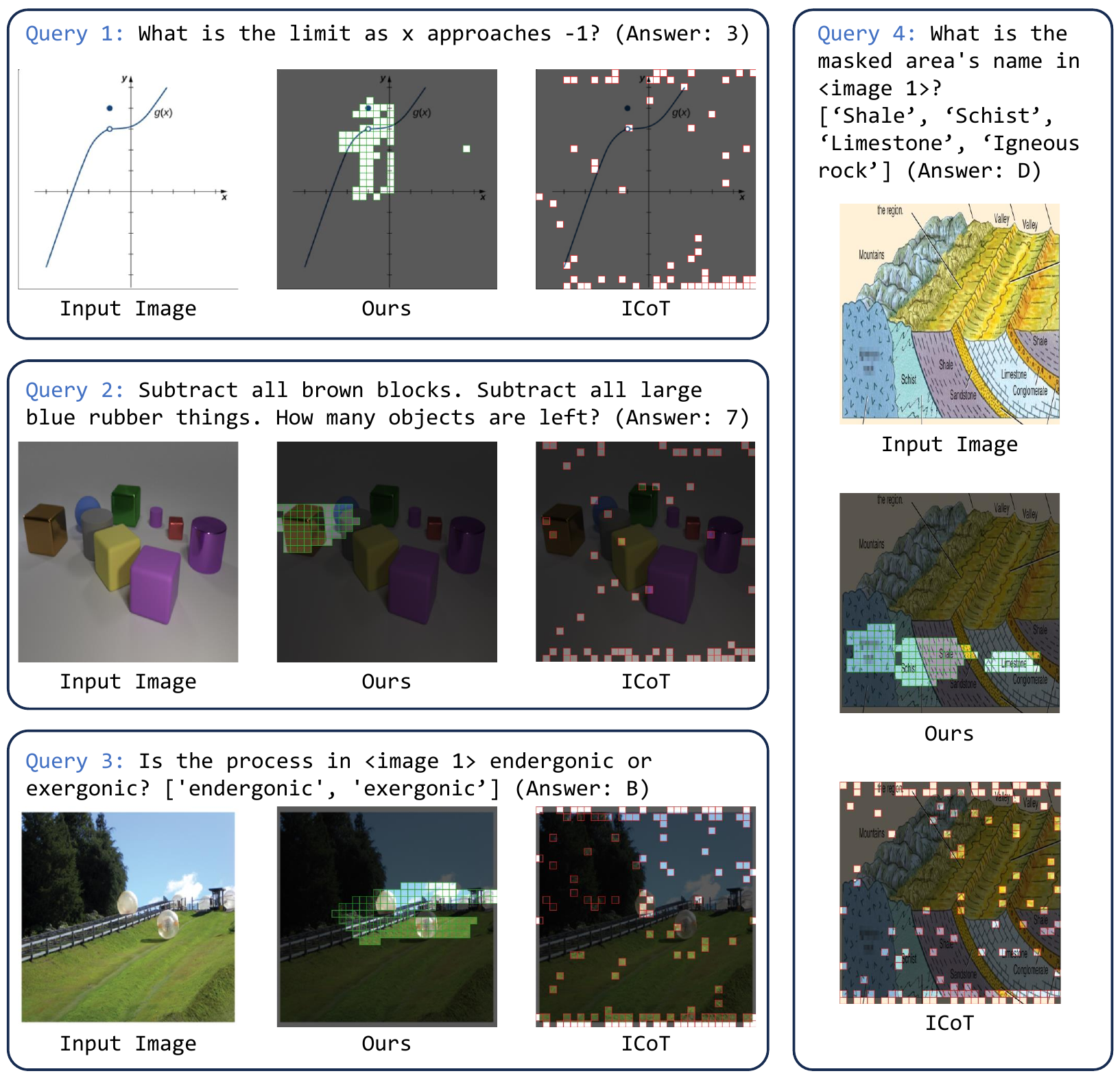}
\caption{\textbf{Visual evidence selected by ADROIT and ICoT using Chameleon-7B.} The first two examples are from MathVista~\cite{mv:mathvista} ($K=64$); the latter two are from MMMU~\cite{mmmu} ($K=128$). Both methods use identical budgets.}
   \label{fig:qualitative visualizations in terms of evidence}
\end{figure}

\textbf{2) Efficacy on Complex Reasoning Tasks.} 
The superiority of ADROIT is remarkably pronounced on the challenging reasoning-heavy datasets, MathVista and MMMU, which demand precise multi-step deduction over complex visual contexts (e.g., geometry, scientific diagrams). In such scenarios, text-only CoT methods hallucinate due to missing visual cues, while existing I-MCoT methods drown the reasoning chain in dense, irrelevant visual noise, impeding strict logical deduction. In contrast, ADROIT precisely extracts the most reasoning-relevant and semantically coherent patches, as shown in the qualitative visualizations in Figure~\ref{fig:qualitative visualizations in terms of evidence}. Consequently, this prevents visual noise from disrupting the rigorous reasoning paths and culminates in striking gains (e.g., +10.3\% relative improvement over AIM-CoT on MMMU using LLaVA-OneVision). 

\textbf{3) Scalability in In-Context Learning (Few-Shot Settings).} 
When extending the prompt context from 0- and 1-shot to 2-, 4-, and 8-shot settings (evaluated on ScienceQA and MathVista), heuristic I-MCoT baselines frequently exhibit diminishing marginal returns. This occurs because aggressively inserting visual patches across multiple in-context demonstrations severely extends the context, diluting the critical in-context learning signal. Conversely, ADROIT maintains robust and monotonic scaling across higher shots. By theoretically guaranteeing the utility of each insertion and maintaining a strictly compact visual token budget, ADROIT ensures that the long-context demonstrations remain highly fluent and densely informative, successfully unlocking the few-shot potential of VLMs in interleaved reasoning.

\begin{table}[t]
\caption{Ablation results; red parentheses indicate absolute degradation.}
\label{tab:ablation study}
\centering
\small
\setlength{\tabcolsep}{5pt}
\begin{tabular}{@{}lllll@{}}
\toprule
Variant & LLaVA-W & M3CoT & ScienceQA & PPL \\
\midrule
ADROIT & 31.9 & 32.4 & 56.3 & 9.3 \\
\midrule
ICoT+OTP & 28.0 (\textcolor{red}{-3.9}) & 30.3 (\textcolor{red}{-2.1}) & 52.5 (\textcolor{red}{-3.8}) & 12.4 \\ 
$p$+OTP & 28.6 (\textcolor{red}{-3.3}) & 30.8 (\textcolor{red}{-1.6}) & 53.7 (\textcolor{red}{-2.6}) & 10.8 \\
\midrule
VST+ICoT & 28.2 (\textcolor{red}{-3.7}) & 31.2 (\textcolor{red}{-1.2}) & 52.8 (\textcolor{red}{-3.5}) & 11.7 \\
VST+full & 21.5 (\textcolor{red}{-10.4}) & 22.7 (\textcolor{red}{-9.7}) & 44.6 (\textcolor{red}{-11.7}) & 26.8 \\
\midrule
ICoT & 25.2 (\textcolor{red}{-6.7}) & 29.8 (\textcolor{red}{-2.6}) & 51.0 (\textcolor{red}{-5.3}) & 16.6 \\
\bottomrule
\end{tabular}

\end{table}

\subsection{Ablation Study}
\label{sec:ablation study}

In this section, we conduct an ablation study to isolate the contributions of the VST and OTP modules. To evaluate VST, we substitute it with two variants: (1) inserting at newline characters (ICoT+OTP), and (2) inserting with an empirically tuned probability $p$ after each period ($p$+OTP). To evaluate OTP, we replace it with two variants: (1) inserting the top-$K$ most attended patches (VST+ICoT), and (2) inserting all patches of the full image (VST+full). We also compare against the standard ICoT baseline. The experimental results are summarized in Table~\ref{tab:ablation study}, yielding the following observations:

\textbf{1) Criticality of VST.} 
As shown in Table~\ref{tab:ablation study}, replacing VST with heuristic triggers severely degrades both performance and reasoning fluency. 
For instance, ICoT+OTP incurs a 3.9 absolute drop on LLaVA-W and worsens PPL from 9.3 to 12.4. 
Furthermore, even with meticulously tuned, low insertion frequencies ($p \in \{0.1, 0.2\}$ across three benchmarks), $p$+OTP still fails to navigate the information-fluency trade-off (-3.3 on LLaVA-W), indicating that arbitrary insertions irrecoverably disrupt reasoning. Conversely, VST precisely captures critical \textit{insertion moments}, integrating visual evidence only when informational benefits strictly outweigh fluency costs.

\textbf{2) Criticality of OTP.} 
Ablating OTP underscores the necessity of compact, semantic-aware evidence selection. Incorporating all visual tokens (VST+full) catastrophically degrades performance (e.g., -11.7 on ScienceQA) and fluency (PPL exploding to 26.8). This corroborates our finding (Section~\ref{sec:motivation_part_2}) that excessive visual context severely impairs autoregressive reasoning. Moreover, ADROIT significantly outperforms the attention-guided VST+ICoT (+3.7 on LLaVA-W, -2.4 PPL). This proves that simple attention scores struggle to proxy complex reasoning demands. In contrast, OTP's principled joint optimization of visual supply, reasoning demand, and semantic coherence remains essential.

\textbf{3) Synergistic Effect of VST and OTP.}
The ablation results in Table~\ref{tab:ablation study} reveal a strong synergy between VST and OTP. Across all three benchmarks, their combined application yields performance improvements greater than the sum of their individual effects. For instance, on M3CoT, VST and OTP individually improve accuracy over the baseline by +1.4 and +0.5, respectively. However, when integrated into the full ADROIT framework, they produce a +2.6 improvement, exceeding the expected additive gain of +1.9. This super-additive behavior is consistent for LLaVA-W (+6.7 combined vs. +5.8 expected) and ScienceQA (+5.0 combined vs. +3.3 expected).  These findings strongly suggest that the when (VST) and the what (OTP) of visual insertion are inextricably linked, a principle from which ADROIT derives its superior performance.

\textbf{4) Fluency Analysis.} 
The PPL of ICoT is as high as 16.6. While the single-component variants (VST+ICoT and ICoT+OTP) both offer marginal fluency improvements, the full ADROIT model is the only variant to dramatically restore fluency, achieving a PPL of 9.3. This demonstrates that both VST and OTP are required to effectively mitigate fluency impairment. The VST+full variant shows a catastrophic PPL of 26.8, which directly corresponds to its collapsed task performance. With the importance of OTP highlighted, this result provides conclusive evidence for our finding in Section~\ref{sec:motivation_part_2}: inserting an overabundance of visual tokens, even if triggered appropriately, destroys reasoning fluency and leads to catastrophic performance degradation.

\subsection[Hyperparameter Robustness Analysis]{Hyperparameter Robustness Analysis ($\tau$, $K$)}
\label{sec:robustness_and_tradeoff}

\begin{figure}[t]
    \centering
    \includegraphics[width=\linewidth]{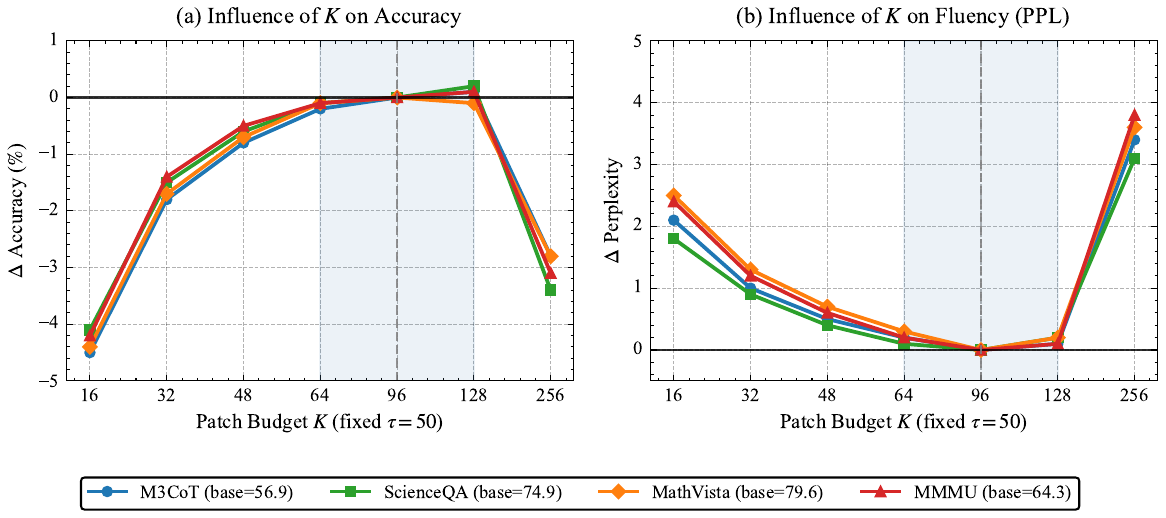}
    \caption{Effect of OTP's patch budget $K$ on accuracy and fluency ($\tau=50$); shading marks the optimal range.}
    \label{fig:robustness_k}
\end{figure}

We investigate the sensitivity of ADROIT to the VST trigger threshold $\tau$ and OTP visual-token budget $K$ over broad ranges. Using LLaVA-OneVision1.5-8B on four benchmarks, we report relative changes in accuracy and PPL against the unified default $\tau=50,K=96$. Figures~\ref{fig:robustness_tau}--\ref{fig:robustness_k} and Table~\ref{tab:extreme_budget} support three observations:

\begin{figure}[t]
    \centering
    \includegraphics[width=\linewidth]{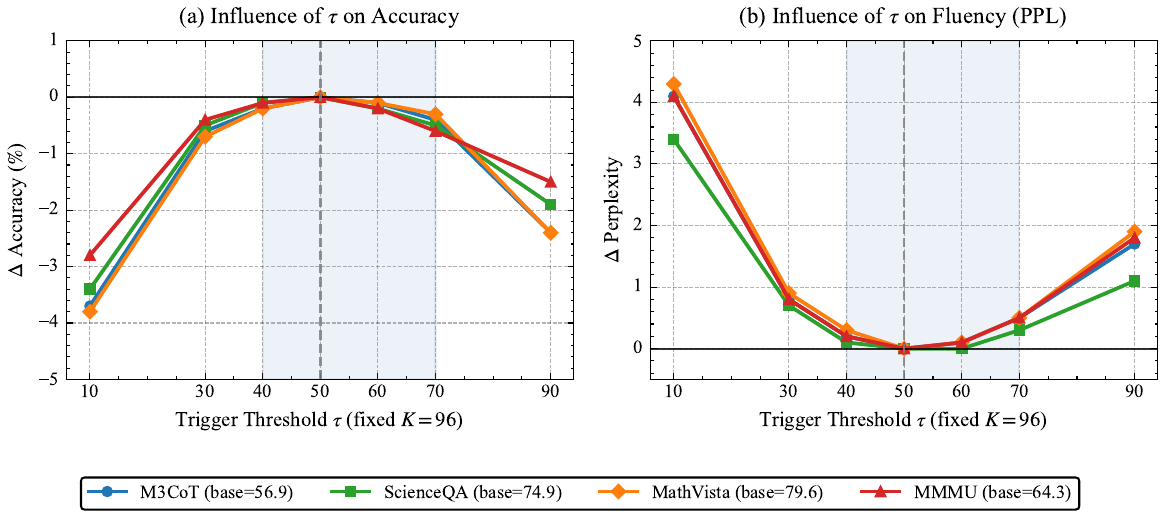}
    \caption{Effect of the VST threshold $\tau$ on accuracy and fluency ($K=96$); shading marks the stable range.}
    \label{fig:robustness_tau}
\end{figure}

\textbf{1) Robustness without Dataset-Specific Tuning.} 
ADROIT exhibits robust performance across a broad range of hyperparameter values. For the trigger threshold $\tau$, the performance curve forms a stable plateau spanning $\tau\in[40,70]$, where the fluctuation in $\Delta$Accuracy is below $0.5\%$ on all four benchmarks (Figure~\ref{fig:robustness_tau}). A similar phenomenon holds for the patch budget $K$: any value in $K\in[64,128]$ consistently yields near-optimal performance (Figure~\ref{fig:robustness_k}). These results show that ADROIT does not require meticulous dataset-specific tuning; the unified default $\tau=50,K=96$ generalizes effectively across diverse reasoning tasks.

\textbf{2) Robustness under Extreme Token Budgets.} 
To evaluate ADROIT under extremely tight budgets of visual tokens, we restrict $K \in \{2, 4, 8, 16\}$. Table~\ref{tab:extreme_budget} shows that ADROIT consistently outperforms baselines across all benchmarks. Notably, while AIM-CoT and ICoT exhibit marginal gains as $K$ increases, ADROIT effectively capitalizes on the expanded budget. For instance, on LLaVA-W, ADROIT's performance surges by 5.5 points ($K=2$ to $16$), whereas AIM-CoT stagnates with a 0.5-point improvement. This widening gap highlights ADROIT's superior visual token efficiency, enabled by OTP's ability to pinpoint critical patches under strict constraints.

\textbf{3) Validation of the Information-Fluency Trade-off.} 
Beyond proving hyperparameter robustness, the extended evaluation at the extreme ends of $\tau$ and $K$ precisely corroborates our core hypothesis established in Section~\ref{sec:motivation}. 
On the one hand, when visual insertions are overly aggressive---either triggered too frequently ($\tau=10$) or introducing excessive visual tokens ($K=256$)---we observe a sharp decline in accuracy that mirrors a sudden surge in Perplexity ($\Delta\text{PPL} > +3.0$). 
This highlights the critical trade-off between information and fluency identified in this study.
On the other hand, when the criteria become excessively strict ($\tau=90$) or the visual budget is too sparse ($K=16$), the model accuracy also degrades. Interestingly, the Perplexity remains relatively low in these scenarios, indicating that while the generated reasoning chains are fluent, the model fails to deduce the correct answer with the fine-grained visual clues absent.

\begin{table}[t]
\centering
\caption{Performance under extremely small visual-token budgets.}
\label{tab:extreme_budget}
\small 
\setlength{\tabcolsep}{4pt}
\renewcommand{\arraystretch}{0.85}
\begin{tabular}{lccccc}
\toprule
{Method} & {$K=2$} & {$K=4$} & {$K=8$} & {$K=16$} & {Best} \\ \midrule
\rowcolor[gray]{.95} \multicolumn{6}{l}{\textit{LLaVA-W (ROUGE-L)}} \\ 
ADROIT (ours) & \textbf{24.1} & \textbf{24.6} & \textbf{27.2} & \textbf{29.6} & \textbf{31.9} \\
AIM-CoT & 24.0 & 24.1 & 24.3 & 24.5 & 29.8 \\
ICoT & 23.7 & 23.7 & 23.8 & 24.0 & 25.2 \\ \addlinespace[2pt]
\rowcolor[gray]{.95} \multicolumn{6}{l}{\textit{M3CoT (Acc.)}} \\
ADROIT (ours) & \textbf{28.4} & \textbf{28.8} & \textbf{30.0} & \textbf{31.0} & \textbf{32.4} \\
AIM-CoT & 28.3 & 28.4 & 28.6 & 28.8 & 31.4 \\
ICoT & 28.0 & 28.0 & 28.1 & 28.2 & 29.8 \\ \addlinespace[2pt]

\rowcolor[gray]{.95} \multicolumn{6}{l}{\textit{ScienceQA (Acc.)}} \\
ADROIT (ours) & \textbf{49.8} & \textbf{50.2} & \textbf{52.5} & \textbf{54.0} & \textbf{56.3} \\
AIM-CoT & 49.5 & 49.6 & 49.8 & 50.0 & 53.1 \\
ICoT & 49.0 & 49.0 & 49.1 & 49.2 & 51.0 \\ \bottomrule
\end{tabular}
\end{table}

\subsection{Complexity Analysis of ADROIT}

While VST requires a lookahead forward pass, KV caching limits its incremental complexity to be linear in the visual budget, $\mathcal{O}(K)$. In practice, ADROIT introduces only marginal overhead compared with the simple heuristic ICoT~\cite{icot}. It takes $\sim$15.5s per instance and is \textbf{$\sim$40\% faster} than the active-probing AIM-CoT~\cite{aimcot} ($\sim$25.8s), while achieving the gains in Table~\ref{tab: main results}. This confirms the practical cost-effectiveness of ADROIT.

\section{Conclusion}

In this study, we identify the information-fluency trade-off, a critical yet overlooked issue in visual reasoning. We introduce ADROIT, a principled framework that explicitly models and resolves this tension through two modules: VST, which theoretically guarantees the informational benefit of triggered insertions, and OTP, which selects the compact, maximally relevant, and coherent visual evidence at critical moments. Experiments across diverse configurations confirm that ADROIT significantly outperforms the existing approaches, remaining robust yet deployable across broad hyperparameter settings.


\begin{acks}
This work was partially supported by the National Natural Science Foundation of China (Project No. 62073272), the Guangdong Basic and Applied Basic Research Foundation under Grant No. 2024A\allowbreak1515\allowbreak011949 and 2026A\allowbreak1515\allowbreak011672, the Shenzhen Science and Technology Program under Grant No. GXWD2023\allowbreak113011\allowbreak0308001, JCYJ2025\allowbreak060414\allowbreak5617023, 
and SYSPG2024\allowbreak121117\allowbreak3609009.
\end{acks}

\bibliographystyle{ACM-Reference-Format}
\balance
\bibliography{sample-base}

@String{Computer = "{IEEE} Computer" }

@String{Springer = "Springer-Verlag" }

@article{perplexity_1,
  title={Stepwise perplexity-guided refinement for efficient chain-of-thought reasoning in large language models},
  author={Cui, Yingqian and He, Pengfei and Zeng, Jingying and Liu, Hui and Tang, Xianfeng and Dai, Zhenwei and Han, Yan and Luo, Chen and Huang, Jing and Li, Zhen and others},
  journal={arXiv preprint arXiv:2502.13260},
  year={2025}
}

@article{perplexity_2,
  title={Contrastive perplexity for controlled generation: An application in detoxifying large language models},
  author={Klein, Tassilo and Nabi, Moin},
  journal={arXiv preprint arXiv:2401.08491},
  year={2024}
}

@inproceedings{perplexity_3,
  title={Plug-in Language Model: Controlling Text Generation with a Simple Regression Model},
  author={Yang, Nai-Chi and Ma, Wei-Yun and Cheng, Pu-Jen},
  booktitle={Findings of the Association for Computational Linguistics: NAACL 2024},
  pages={2165--2181},
  year={2024}
}

@article{perplexity_4,
  title={Evaluating Text Style Transfer Evaluation: Are There Any Reliable Metrics?},
  author={Mukherjee, Sourabrata and Ojha, Atul Kr and McCrae, John P and Dusek, Ondrej},
  journal={arXiv preprint arXiv:2502.04718},
  year={2025}
}

@inproceedings{perplexity_5,
  title={Controlling large language models through concept activation vectors},
  author={Zhang, Hanyu and Wang, Xiting and Li, Chengao and Ao, Xiang and He, Qing},
  booktitle={Proceedings of the AAAI Conference on Artificial Intelligence},
  volume={39},
  number={24},
  pages={25851--25859},
  year={2025}
}

@article{aimcot,
  title={AIMCoT: Active Information-driven Multimodal Chain-of-Thought for Vision-Language Reasoning},
  author={Li, Xiping and Ma, Jianghong},
  journal={arXiv preprint arXiv:2509.25699},
  year={2025}
}

@inproceedings{icot,
  title={Interleaved-modal chain-of-thought},
  author={Gao, Jun and Li, Yongqi and Cao, Ziqiang and Li, Wenjie},
  booktitle={Proceedings of the Computer Vision and Pattern Recognition Conference},
  pages={19520--19529},
  year={2025}
}

@misc{llava-w,
    title={LLaVA-NeXT: Improved reasoning, OCR, and world knowledge},
    url={https://llava-vl.github.io/blog/2024-01-30-llava-next/},
    author={Liu, Haotian and Li, Chunyuan and Li, Yuheng and Li, Bo and Zhang, Yuanhan and Shen, Sheng and Lee, Yong Jae},
    month={January},
    year={2024}
}

@article{m3cot,
  title={M3CoT: A Novel Benchmark for Multi-Domain Multi-step Multi-modal Chain-of-Thought},
  author={Chen, Qiguang and Qin, Libo and Zhang, Jin and Chen, Zhi and Xu, Xiao and Che, Wanxiang},
  journal={arXiv preprint arXiv:2405.16473},
  year={2024}
}

@article{sqa,
  title={Scienceqa: A novel resource for question answering on scholarly articles},
  author={Saikh, Tanik and Ghosal, Tirthankar and Mittal, Amish and Ekbal, Asif and Bhattacharyya, Pushpak},
  journal={International Journal on Digital Libraries},
  volume={23},
  number={3},
  pages={289--301},
  year={2022},
  publisher={Springer}
}

@article{qwen,
  title={Qwen2-vl: Enhancing vision-language model's perception of the world at any resolution},
  author={Wang, Peng and Bai, Shuai and Tan, Sinan and Wang, Shijie and Fan, Zhihao and Bai, Jinze and Chen, Keqin and Liu, Xuejing and Wang, Jialin and Ge, Wenbin and others},
  journal={arXiv preprint arXiv:2409.12191},
  year={2024}
}

@inproceedings{ccdot,
  title={Compositional chain-of-thought prompting for large multimodal models},
  author={Mitra, Chancharik and Huang, Brandon and Darrell, Trevor and Herzig, Roei},
  booktitle={Proceedings of the IEEE/CVF Conference on Computer Vision and Pattern Recognition},
  pages={14420--14431},
  year={2024}
}

@article{ddcot,
  title={Ddcot: Duty-distinct chain-of-thought prompting for multimodal reasoning in language models},
  author={Zheng, Ge and Yang, Bin and Tang, Jiajin and Zhou, Hong-Yu and Yang, Sibei},
  journal={Advances in Neural Information Processing Systems},
  volume={36},
  pages={5168--5191},
  year={2023}
}

@article{mmcot,
  title={Multimodal chain-of-thought reasoning in language models},
  author={Zhang, Zhuosheng and Zhang, Aston and Li, Mu and Zhao, Hai and Karypis, George and Smola, Alex},
  journal={arXiv preprint arXiv:2302.00923},
  year={2023}
}

@article{scaffold,
  title={Scaffolding coordinates to promote vision-language coordination in large multi-modal models},
  author={Lei, Xuanyu and Yang, Zonghan and Chen, Xinrui and Li, Peng and Liu, Yang},
  journal={arXiv preprint arXiv:2402.12058},
  year={2024}
}

@article{chameleon,
  title={Chameleon: Mixed-modal early-fusion foundation models},
  author={Team, Chameleon},
  journal={arXiv preprint arXiv:2405.09818},
  year={2024}
}

@article{perplexity_quality_2,
  title={Correct Reasoning Paths Visit Shared Decision Pivots},
  author={Cho, Dongkyu and Zhang, Amy BZ and Fehri, Bilel and Wang, Sheng and Chunara, Rumi and Song, Rui and Cai, Hengrui},
  journal={arXiv preprint arXiv:2509.21549},
  year={2025}
}

@article{perplexity_quality_3,
  title={A Theoretical Study on Bridging Internal Probability and Self-Consistency for LLM Reasoning},
  author={Zhou, Zhi and Tan, Yuhao and Li, Zenan and Yao, Yuan and Guo, Lan-Zhe and Li, Yu-Feng and Ma, Xiaoxing},
  journal={arXiv preprint arXiv:2510.15444},
  year={2025}
}

@article{kantorovich_ot,
  title={On the Translocation of Masses.},
  author={Kantorovich, Leonid V},
  journal={Journal of mathematical sciences},
  volume={133},
  number={4},
  year={2006}
}

@article{cot1,
  title={Chain-of-thought prompting elicits reasoning in large language models},
  author={Wei, Jason and Wang, Xuezhi and Schuurmans, Dale and Bosma, Maarten and Xia, Fei and Chi, Ed and Le, Quoc V and Zhou, Denny and others},
  journal={Advances in neural information processing systems},
  volume={35},
  pages={24824--24837},
  year={2022}
}

@article{cot2,
  title={Self-consistency improves chain of thought reasoning in language models},
  author={Wang, Xuezhi and Wei, Jason and Schuurmans, Dale and Le, Quoc and Chi, Ed and Narang, Sharan and Chowdhery, Aakanksha and Zhou, Denny},
  journal={arXiv preprint arXiv:2203.11171},
  year={2022}
}

@article{cot3,
  title={Automatic chain of thought prompting in large language models},
  author={Zhang, Zhuosheng and Zhang, Aston and Li, Mu and Smola, Alex},
  journal={arXiv preprint arXiv:2210.03493},
  year={2022}
}

@article{cot4,
  title={Challenging big-bench tasks and whether chain-of-thought can solve them},
  author={Suzgun, Mirac and Scales, Nathan and Sch{\"a}rli, Nathanael and Gehrmann, Sebastian and Tay, Yi and Chung, Hyung Won and Chowdhery, Aakanksha and Le, Quoc V and Chi, Ed H and Zhou, Denny and others},
  journal={arXiv preprint arXiv:2210.09261},
  year={2022}
}

@misc{cot5,
author = {Li, Xiping and Yang, Aier and Ma, Jianghong and Liu, Kangzhe and Feng, Shanshan and Zhang, Haijun and Zhao, Yi},
year = {2025},
month = {03},
pages = {},
title = {CPGRec+: A Balance-oriented Framework for Personalized Video Game Recommendations},
doi = {10.13140/RG.2.2.17191.25767/1},
}

@article{cot7,
  title={Tree of thoughts: Deliberate problem solving with large language models},
  author={Yao, Shunyu and Yu, Dian and Zhao, Jeffrey and Shafran, Izhak and Griffiths, Tom and Cao, Yuan and Narasimhan, Karthik},
  journal={Advances in neural information processing systems},
  volume={36},
  pages={11809--11822},
  year={2023}
}

@inproceedings{cot8,
  title={Graph of thoughts: Solving elaborate problems with large language models},
  author={Besta, Maciej and Blach, Nils and Kubicek, Ales and Gerstenberger, Robert and Podstawski, Michal and Gianinazzi, Lukas and Gajda, Joanna and Lehmann, Tomasz and Niewiadomski, Hubert and Nyczyk, Piotr and others},
  booktitle={Proceedings of the AAAI conference on artificial intelligence},
  volume={38},
  number={16},
  pages={17682--17690},
  year={2024}
}

@article{roscoe,
  title={Roscoe: A suite of metrics for scoring step-by-step reasoning},
  author={Golovneva, Olga and Chen, Moya and Poff, Spencer and Corredor, Martin and Zettlemoyer, Luke and Fazel-Zarandi, Maryam and Celikyilmaz, Asli},
  journal={arXiv preprint arXiv:2212.07919},
  year={2022}
}

@InProceedings{mmmu,
    author    = {Yue, Xiang and Ni, Yuansheng and Zhang, Kai and Zheng, Tianyu and Liu, Ruoqi and Zhang, Ge and Stevens, Samuel and Jiang, Dongfu and Ren, Weiming and Sun, Yuxuan and Wei, Cong and Yu, Botao and Yuan, Ruibin and Sun, Renliang and Yin, Ming and Zheng, Boyuan and Yang, Zhenzhu and Liu, Yibo and Huang, Wenhao and Sun, Huan and Su, Yu and Chen, Wenhu},
    title     = {MMMU: A Massive Multi-discipline Multimodal Understanding and Reasoning Benchmark for Expert AGI},
    booktitle = {Proceedings of the IEEE/CVF Conference on Computer Vision and Pattern Recognition (CVPR)},
    month     = {June},
    year      = {2024},
    pages     = {9556-9567}
}

@inproceedings{mv:mathvista,
  title={MathVista: Evaluating Mathematical Reasoning of Foundation Models in Visual Contexts},
  author={Lu, Pan and Bansal, Hritik and Xia, Tony and Liu, Jiacheng and Li, Chunyuan and Hajishirzi, Hannaneh and Cheng, Hao and Chang, Kai-Wei and Galley, Michel and Gao, Jianfeng},
  booktitle={The Twelfth International Conference on Learning Representations}
}

@article{llava-ov,
  title={Llava-onevision-1.5: Fully open framework for democratized multimodal training},
  author={An, Xiang and Xie, Yin and Yang, Kaicheng and Zhang, Wenkang and Zhao, Xiuwei and Cheng, Zheng and Wang, Yirui and Xu, Songcen and Chen, Changrui and Zhu, Didi and others},
  journal={arXiv preprint arXiv:2509.23661},
  year={2025}
}

@misc{qwen3,
      title={Qwen3-VL Technical Report}, 
      author={Shuai Bai and Yuxuan Cai and Ruizhe Chen and Keqin Chen and Xionghui Chen and Zesen Cheng and Lianghao Deng and Wei Ding and Chang Gao and Chunjiang Ge and Wenbin Ge and Zhifang Guo and Qidong Huang and Jie Huang and Fei Huang and Binyuan Hui and Shutong Jiang and Zhaohai Li and Mingsheng Li and Mei Li and Kaixin Li and Zicheng Lin and Junyang Lin and Xuejing Liu and Jiawei Liu and Chenglong Liu and Yang Liu and Dayiheng Liu and Shixuan Liu and Dunjie Lu and Ruilin Luo and Chenxu Lv and Rui Men and Lingchen Meng and Xuancheng Ren and Xingzhang Ren and Sibo Song and Yuchong Sun and Jun Tang and Jianhong Tu and Jianqiang Wan and Peng Wang and Pengfei Wang and Qiuyue Wang and Yuxuan Wang and Tianbao Xie and Yiheng Xu and Haiyang Xu and Jin Xu and Zhibo Yang and Mingkun Yang and Jianxin Yang and An Yang and Bowen Yu and Fei Zhang and Hang Zhang and Xi Zhang and Bo Zheng and Humen Zhong and Jingren Zhou and Fan Zhou and Jing Zhou and Yuanzhi Zhu and Ke Zhu},
      year={2025},
      eprint={2511.21631},
      archivePrefix={arXiv},
      primaryClass={cs.CV},
      url={https://arxiv.org/abs/2511.21631}, 
}

@article{cot_2,
  title={Large language models are zero-shot reasoners},
  author={Kojima, Takeshi and Gu, Shixiang Shane and Reid, Machel and Matsuo, Yutaka and Iwasawa, Yusuke},
  journal={Advances in neural information processing systems},
  volume={35},
  pages={22199--22213},
  year={2022}
}

@inproceedings{
cot_5,
title={Verifying Chain-of-Thought Reasoning via its Computational Graph},
author={Zheng Zhao and Yeskendir Koishekenov and Xianjun Yang and Naila Murray and Nicola Cancedda},
booktitle={The Fourteenth International Conference on Learning Representations},
year={2026},
url={https://openreview.net/forum?id=CxiNICq0Rr}
}

@inproceedings{
cot_6,
title={Reasoning Models Can be Accurately Pruned Via Chain-of-Thought Reconstruction},
author={Ryan Lucas and Kayhan Behdin and Zhipeng Wang and Qingquan Song and Shao Tang and Rahul Mazumder},
booktitle={The Fourteenth International Conference on Learning Representations},
year={2026},
url={https://openreview.net/forum?id=tyGfwG6xTh}
}

@inproceedings{
cot_7,
title={Output Supervision Can Obfuscate the Chain of Thought},
author={jacob drori and Luke Marks and Bryce Woodworth and Alex Cloud and Alexander Matt Turner},
booktitle={The Fourteenth International Conference on Learning Representations},
year={2026},
url={https://openreview.net/forum?id=JTX0iqxBjk}
}

@inproceedings{
cot_8,
title={CoT-{RVS}: Zero-Shot Chain-of-Thought Reasoning Segmentation for Videos},
author={Shiu-hong Kao and Yu-Wing Tai and Chi-Keung Tang},
booktitle={The Fourteenth International Conference on Learning Representations},
year={2026},
url={https://openreview.net/forum?id=1RgXNloctI}
}

@inproceedings{
cot_9,
title={Long Chain-of-Thought Reasoning Across Languages},
author={Josh Barua and Seun Eisape and Kayo Yin and Alane Suhr},
booktitle={The Fourteenth International Conference on Learning Representations},
year={2026},
url={https://openreview.net/forum?id=2kKXbsRhYI}
}

@misc{hu2026think,
 title={To Think or Not to Think: Pre-Decisional Reasoning Budgets for Referring Audio-Visual Segmentation},
 author={Hu, Haojie and Chen, Senda and Shen, Ying and Zhang, Lin},
 year={2026},eprint={2610.21613},archivePrefix={arXiv},primaryClass={cs.MM},
 doi={10.48550/arXiv.2610.21613},url={https://arxiv.org/abs/2610.21613}}

\end{document}